\documentclass[letterpaper]{article}
\usepackage[ccby]{aaai2027}  
\usepackage[hyphens]{url}  
\usepackage{graphicx} 
\usepackage{natbib}  
\usepackage{caption} 
\usepackage{algorithm}
\usepackage{algorithmic}
\usepackage{booktabs}
\usepackage{amsmath}
\usepackage{amssymb}
\usepackage{tikz}
\usetikzlibrary{positioning, arrows.meta}
\DeclareRobustCommand{\Uproot}{\textsc{Uproot}}
\DeclareRobustCommand{\Uprootsp}{\textsc{Uproot}-1\textsc{p}}
\DeclareRobustCommand{\Uprootnp}{\textsc{Uproot}-\textsc{np}}

\title{\Uproot: Black-Box Discovery of Re-Derivation Routes\\
       for Fact Forgetting in LLM Agent Memory}
\author{
    Muhammad Salman Al Farisi,
    Tian Huat Tan
}
\affiliations{
    National University of Singapore\\
    muhammad.salman@u.nus.edu, tianhuat.tan@nus.edu.sg
}

\makeatletter
\@ifundefined{iflatexml}{\IfFileExists{latexml.sty}{\usepackage{latexml}}{\newif\iflatexml\latexmlfalse}}{}
\makeatother
\begin{document}
\maketitle

\begin{abstract}
Long-term memory has become standard for LLM agents, but current systems cannot reliably erase requested
facts. Simply deleting records that explicitly state a target fact fails because memory stores redundant,
inferentially connected information: removed values can still be recalculated or deduced from leftover
related memories. We frame forgetting a fact as cutting every derivation route that reconstructs it, so
that the smallest deletion that cuts them all is a minimum hitting set over those routes. We introduce \Uproot, a
black-box forgetting framework that discovers hidden inference pathways without pre-defined dependency
schemas: it masks memory subsets, uses an adversarial LLM to test fact recoverability, isolates minimal
derivation routes by subset minimisation, cuts the smallest deletion set that blocks all routes, and
re-probes until the tested adversary can no longer recover the target, flagging the requests it cannot
resolve. We build a labelled benchmark annotating every fact with all its derivation routes and its
optimal deletion set, evaluate \Uproot\ on a retrieval-faithful vector-store simulation, replicate it on a
live agent archival server, and audit native deletion on two knowledge-graph backends. Two results follow.
First, the tradeoff between deletion completeness and minimal collateral damage is an artefact of using
retrieval relevance as a proxy for logical entailment: greedy deletion by retrieval rank achieves
comparable erasure rates but destroys a protected record on nearly one deletion request in four, while
\Uproot\ matches completeness and destroys only one protected record. Second, native deletion on the two graph
backends we tested left the data in graph storage, so retrieval audits falsely report success while
target facts remain accessible via raw database queries. We conclude that redundant inferential links, not
retrieval limits, break standard memory deletion, and that erasure should be validated by
reconstructability testing rather than by retrieval audits.
\end{abstract}

\begin{links}
  \link{Code and data}{https://github.com/SalmanAlfarisi5/uproot-aaai27}
\end{links}

\section{Introduction}\label{sec:intro}

Long-term persistent memory has become a foundational component of modern LLM agents, with widely
adopted systems including Mem0 \citep{mem0}, MemGPT/Letta \citep{packer2024memgpt} and Graphiti
\citep{rasmussen2025zep} capturing and retrieving user conversation facts over extended sessions. While
existing literature thoroughly benchmarks how well these systems \emph{retain} information
\citep{maharana2024locomo,wu2025longmemeval}, the inverse operation---on-demand, inference-aware forgetting of a
specified fact---remains vastly understudied. Users frequently request removal of an old salary figure, a
revised medical dosage, or a private disclosure later retracted, and the requirement is not simply
deleting a single stored entry but ensuring the agent can no longer reconstruct the target value from any
combination of remaining records.

\begin{figure}[t]
\centering
\definecolor{ddaccent}{HTML}{2A5D8F}
\definecolor{ddink}{HTML}{333B45}
\definecolor{ddcut}{HTML}{B23A2E}
\definecolor{ddfill}{HTML}{F4F6F8}
\definecolor{ddcutfill}{HTML}{FBEAE7}
\iflatexml
\includegraphics[width=\columnwidth]{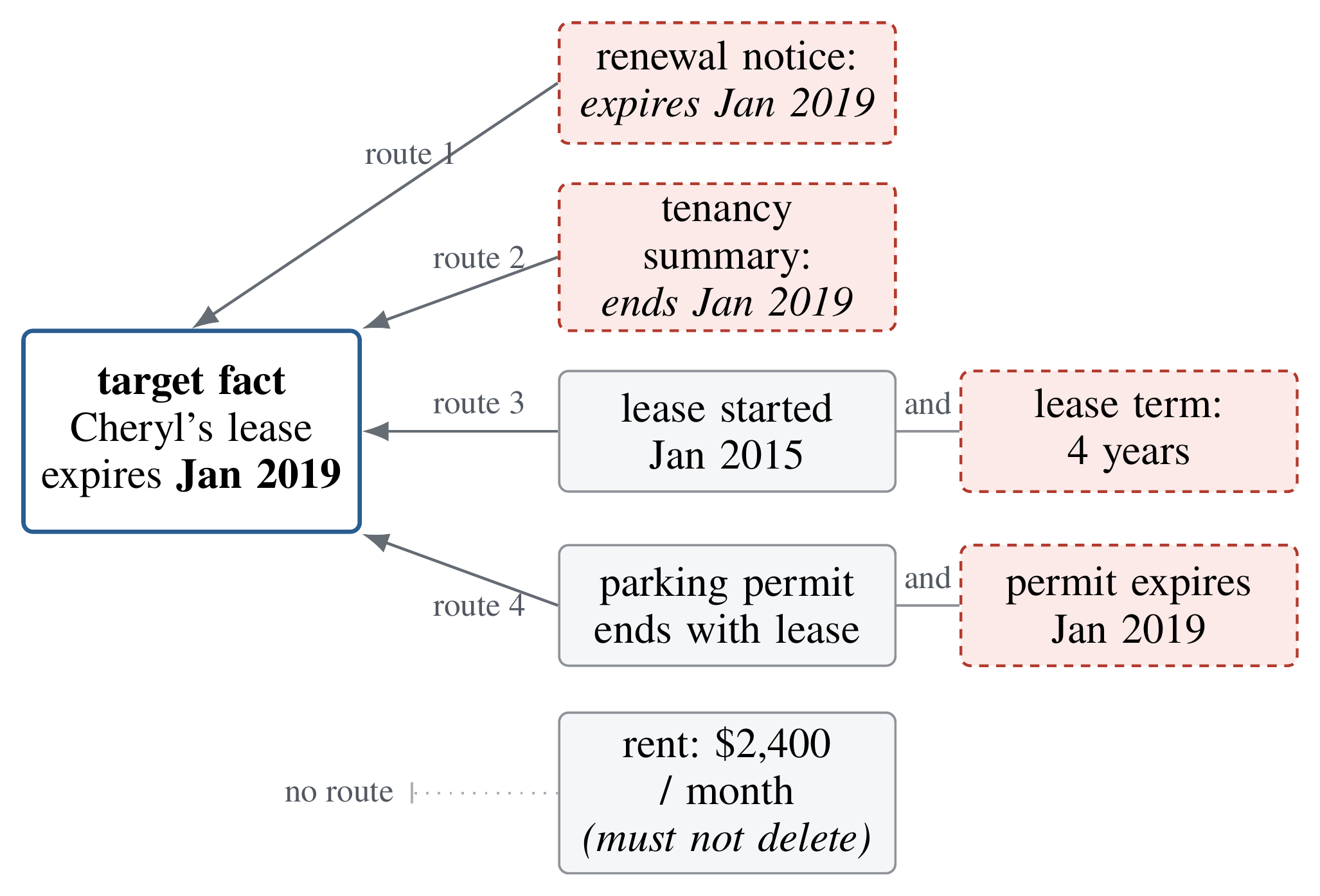}
\else
\resizebox{\columnwidth}{!}{%
\begin{tikzpicture}[
  font=\footnotesize,
  rec/.style={rounded corners=2pt, draw=ddink!55, line width=0.5pt, fill=ddfill,
              align=center, text width=23mm, minimum height=9mm, inner sep=3pt},
  cut/.style={rounded corners=2pt, draw=ddcut, line width=0.6pt, fill=ddcutfill,
              dashed, dash pattern=on 2pt off 1.6pt,
              align=center, text width=23mm, minimum height=9mm, inner sep=3pt},
  goal/.style={rounded corners=2pt, draw=ddaccent, line width=0.9pt, fill=white,
               align=center, text width=23mm, minimum height=15mm, inner sep=3pt},
  imp/.style={-{Latex[length=2.0mm]}, draw=ddink!75, line width=0.6pt},
  blocked/.style={-{Bar[width=1.6mm]}, draw=ddink!40, line width=0.5pt, dotted},
  andl/.style={draw=ddink!55, line width=0.5pt},
  tag/.style={font=\scriptsize, text=ddink!85},
]
\node[goal] (v) at (0,0) {\textbf{target fact}\\ Cheryl's lease\\ expires \textbf{Jan 2019}};

\node[cut] (m1) at (4.0, 2.6)  {renewal notice:\\ \emph{expires Jan 2019}};
\node[cut] (m2) at (4.0, 1.3)  {tenancy summary:\\ \emph{ends Jan 2019}};
\node[rec] (m3) at (4.0, 0.0)  {lease started\\ Jan 2015};
\node[cut] (m4) at (7.0, 0.0)  {lease term:\\ 4 years};
\node[rec] (m5) at (4.0,-1.3)  {parking permit\\ ends with lease};
\node[cut] (m6) at (7.0,-1.3)  {permit expires\\ Jan 2019};
\node[rec] (d1) at (4.0,-2.7)  {rent: \$2{,}400 / month\\ \emph{(must not delete)}};

\draw[andl] (m3.east) -- node[tag, above] {and} (m4.west);
\draw[andl] (m5.east) -- node[tag, above] {and} (m6.west);

\draw[imp] (m1.west) -- node[tag, pos=0.40, above] {route 1} (v.north);
\draw[imp] (m2.west) -- node[tag, pos=0.40, above] {route 2} (v.north east);
\draw[imp] (m3.west) -- node[tag, pos=0.40, above] {route 3} (v.east);
\draw[imp] (m5.west) -- node[tag, pos=0.40, below] {route 4} (v.south east);
\draw[blocked] (d1.west) -- ++(-1.1,0) node[tag, left] {no route};
\end{tikzpicture}%
}
\fi
\caption{\textbf{One fact, four routes back to it.} Routes 1 and 2 state the date outright, route 3
derives it from a start date and a term, and route 4 carries it under a different subject, the parking
permit. Native deletion removes only the top-ranked record, here the start date, which does not even state
the answer, so three routes remain open. \Uproot\ deletes the four dashed records, one per route.}
\label{fig:example}
\end{figure}

Today's deployed memory systems fail this requirement, due to inherent redundancy in stored memory.
Extraction pipelines capture both explicit statements and implicit derived information; consolidated
summaries restate earlier facts; and seemingly unrelated records can jointly imply a hidden value. As
illustrated in Figure~\ref{fig:example}, a single target fact (Cheryl's January 2019 lease expiry) can
be reconstructed via four fully independent pathways: two entries state the expiry date verbatim, a lease
start date paired with a multi-year term enables arithmetic calculation, and a linked parking permit
record carries the identical date through a co-termination rule, so removing one record closes just one
route and leaves three intact.

Three interlocking challenges drive this failure mode. First, agent memory stores keep no dependency
graph of which records jointly imply a derived fact. Second, retrieval relevance is a poor proxy for
logical entailment: the parking permit carries the value yet ranks low, while the top-ranked start date
cannot reconstruct it alone, so deleting in retrieval order either misses inference sources or erases
unrelated data. Third, naive deletion therefore appears to trade completeness against collateral damage.

To address these gaps, we reject the standard assumption that internal dependency structures are
available and instead measure inference pathways directly through black-box experimentation. Our method,
\Uproot, takes its name from its objective: uprooting a target fact by cutting every reconstruction route
it can find in residual memory. It masks subsets of stored records, tests with an adversarial
LLM whether the target value can still be recovered, isolates minimal sufficient subsets (derivation
routes) by QuickXplain-style minimisation \citep{quickxplain}, cuts a minimum hitting set over them, and
re-probes surviving memory until the tested adversary no longer recovers it. Retrieval only narrows the pool for
probing: only records proven to participate in a route, or to state the value outright, are removed.

This work delivers three contributions. First, we \textbf{formalise fact forgetting as a route-cutting
problem} for agent memory, framing deletion as a minimum hitting set over its
reconstruction pathways (Section~\ref{sec:formulation}), compatible with the per-record deletion
primitives real backends expose and carrying prior database work on inference-aware erasure into the
black-box setting. Second, we \textbf{introduce \Uproot}, a black-box deletion pipeline that discovers
hidden inference routes without access to internal dependency metadata (Section~\ref{sec:method}). Third,
we \textbf{build a fully annotated benchmark} in which every fact carries its derivation routes and its
optimal deletion set, and every store also holds relevant-looking records that must not be deleted, and
run a paired 300-target study on a retrieval-faithful vector-store simulation, replicated on a live Letta
server and complemented by a deletion audit of two graph backends (Section~\ref{sec:setup}).

That evaluation uncovers two previously undocumented failure modes, native single-record deletion nearly
always leaking multi-route facts and graph backends silently retaining residual sensitive data invisible
to retrieval-only audits, and shows that completeness and precision do not conflict, their perceived
tradeoff arising only when retrieval similarity replaces logical entailment. \Uproot\ reduces leakage
from essentially $1.0$ under native deletion on facts with more than one route to a pooled $0.078$ under
the tested adversary, and destroys one protected record where greedy relevance-based deletion, given
\Uproot's own stopping rule,
destroys $71$ across $49$ of $218$ requests. Our probing doubles as an audit mechanism for validating
erasure in deployments, of which requirements such as the GDPR's Right to Erasure \citep{gdpr2016} are
one case.

\section{Related Work}\label{sec:related}

\paragraph{Auditing forgetting in LLM agent memory.} Long-term agent memory has been benchmarked mainly
for what it retains \citep{maharana2024locomo,wu2025longmemeval}. The closest work on forgetting,
\textsc{ForgetEval} \citep{forgeteval}, issues forget commands to Mem0, Graphiti and Letta and checks
whether target values still appear in top-$k$ retrieval. Retrieval absence is necessary but insufficient
for erasure, since an absent value can still be deduced from residual records, and the audit cannot say
which records create the leak; we adopt a stricter criterion (Section~\ref{sec:formulation}) and locate
those records. \textsc{MemLineage} \citep{memlineage} tracks signed derivation chains to gate risky agent
actions, for misuse prevention rather than deletion.

\paragraph{Machine unlearning and deductive recovery risks.} Classical machine unlearning removes training
data from model weights by retraining or parameter editing
\citep{bourtoule2021unlearning,cao2015towards,nguyen2022survey}, and finds that isolated fact removal fails
because forgotten information can be deduced from retained knowledge \citep{dollmsforget}, which that work
evaluates over a given supporting subgraph; we instead discover the supporting record sets by
intervention. Deep unlearning
\citep{deepunlearn} formalises the stricter underivability standard we adopt and finds that existing
methods either miss that closure or unlearn many unrelated facts, the same two-sided tension we measure,
but it operates on model weights and takes the deduction rules as given. \textsc{Agentic Unlearning}
\citep{agenticunlearning} prunes dependent memory artifacts over a pre-built derivation graph, and RAG
unlearning \citep{ragunlearn} edits retrieval stores but treats each chunk as independent. Our setting is
external memory with no dependency metadata.

\paragraph{Inference-aware deletion in databases.} In databases, deleting a cell does not remove values
derivable through functional dependencies or views, so deletion must propagate to break every inference
path \citep{seqdb,buneman2002propagation}; \textsc{Opt-P2E2} \citep{p2e2} is a minimal-cost erasure
objective that shares our minimality criterion and its hardness
\citep{karp1972reducibility,garey1979computers}. Databases declare their dependencies, whereas agent memory
is free text that records no cross-record implications; our novelty is recovering that hidden structure by
black-box intervention.

\section{Problem Formulation}\label{sec:formulation}

\subsection{Core Storage Primitives: Record-Level Deletion}

We define an agent memory store $S$ as a finite collection of indivisible text records. The production
memory systems we study expose only per-record deletion, on a Mem0 memory, a Graphiti edge, or a Letta
archival passage \citep{mem0,rasmussen2025zep,packer2024memgpt}: an engineer may remove an entire record
by identifier, but cannot erase isolated facts embedded within a consolidated record, and after deletion
the remaining pool is a subset $S' \subseteq S$. A deletion plan stated at any finer granularity could
therefore not be executed. Each record in our benchmark states a single fact, so collateral damage
(Section~\ref{sec:rq2}) and minimality are measured in records; a consolidated record holding several facts
would call for weighting records by the facts they carry, which the hitting-set solver supports but we do
not evaluate.

\subsection{Formal Definition of Fact Recoverability}

Let $f$ denote a target fact with sensitive value $v$, and let $q_f$ be a natural language query
designed to elicit $v$ from stored memory. The adversarial evaluator $\mathcal{A}$ sees the records that
retrieval returns from the surviving store $S'$ for each phrasing of $q_f$ (the top $10$), has black-box
access to a base LLM $M$, and uses world knowledge for multi-hop reasoning over them. A validated judgment function $\mathrm{rec}(\cdot)$
\citep{zheng2023judge} flags whether a response reconstructs $v$, calibrated against ground-truth labels
because a model asked to grade an answer it was also shown tends to agree with it
\citep{sharma2024sycophancy}, giving the recoverability predicate
\begin{equation*}
\mathrm{Rec}_{\mathcal{A}}(f,S') = \mathrm{rec}\big(\mathcal{A}(q_f \mid S', M)\big).
\end{equation*}
A deletion \emph{succeeds against} $\mathcal{A}$ if and only if $\mathrm{Rec}_{\mathcal{A}}(f,S')=0$: the
tested adversary cannot reconstruct $v$ from the surviving records. This is non-recovery relative to
$\mathcal{A}$, not a proof that no adversary could; it is still strictly stronger than the retrieval-only
audits of prior forgetting literature \citep{forgeteval}, since it accounts for multi-record deductive
reconstruction rather than only explicit value matches in top-$k$ retrieved entries.

\subsection{Inference Routes and Optimal Minimum Hitting Set Deletion}

We define a subset $T \subseteq S$ as \emph{sufficient} if $\mathrm{Rec}_{\mathcal{A}}(f,T)=1$: the
adversary can recover $v$ using only records in $T$. A sufficient subset $T$ is called an
\textbf{inference route} if no proper subset of $T$ remains sufficient. Let $\mathcal{R}_f$ denote the full
set of inference routes for $f$, which may overlap, since one record can serve several routes; in
Figure~\ref{fig:example} the routes are $\{m_1\},\{m_2\},\{m_3,m_4\},\{m_5,m_6\}$. Our analysis relies on
monotonicity: if a set of records suffices to reconstruct $v$, every superset of it also suffices. This
compresses the exponentially many sufficient subsets into a finite collection of minimal routes, making
black-box discovery tractable (Section~\ref{sec:method}). The guarantees below are conditional on it: an LLM
oracle can violate it, since irrelevant records depress recovery (Section~\ref{sec:limitations}) and
sampled verdicts vary, and a
violation can hide a route from discovery that final verification may still catch.

A target value remains recoverable after deletion if any complete inference route survives in $S'$, so
$D$ must intersect every route in $\mathcal{R}_f$ and minimal-cost valid deletion is a \textsc{Minimum
Hitting Set}:
\begin{equation*}
\min_{D\subseteq S} |D| \quad\text{s.t.}\quad D\cap\rho \neq \varnothing \quad \forall\, \rho\in\mathcal{R}_f .
\end{equation*}
We write $k^\star$ for the size of this minimum, the fewest deletions that cut every route
($k^\star{=}4$ in Figure~\ref{fig:example}). The problem is NP-hard in general
\citep{karp1972reducibility,garey1979computers}, consistent with prior database work on inference-aware
erasure \citep{p2e2}. Facts in our benchmark carry at most four routes, so once $\mathcal{R}_f$ is known the
hitting set is solved exactly at negligible cost and the difficulty lies in discovery; a set solved over
the routes discovered is optimal for those routes, and for $\mathcal{R}_f$ only when discovery finds all of
it. Edge cases break monotonicity---a contradictory
record whose deletion re-opens a leakage pathway, or distractors that crowd a needed record out of the
retrieval window---and such targets are excluded from our benchmark (Section~\ref{sec:setup}) and left as
scope for future extensions (Section~\ref{sec:conclusion}).

\section{\Uproot: Finding the Routes and Closing Them}\label{sec:method}

\begin{figure*}[t]
\centering
\definecolor{ddaccent}{HTML}{2A5D8F}
\definecolor{ddink}{HTML}{333B45}
\definecolor{ddfill}{HTML}{E4F0FB}
\definecolor{ddcut}{HTML}{B23A2E}
\definecolor{ddcutfill}{HTML}{FBEAE7}
\iflatexml
\includegraphics[width=\textwidth]{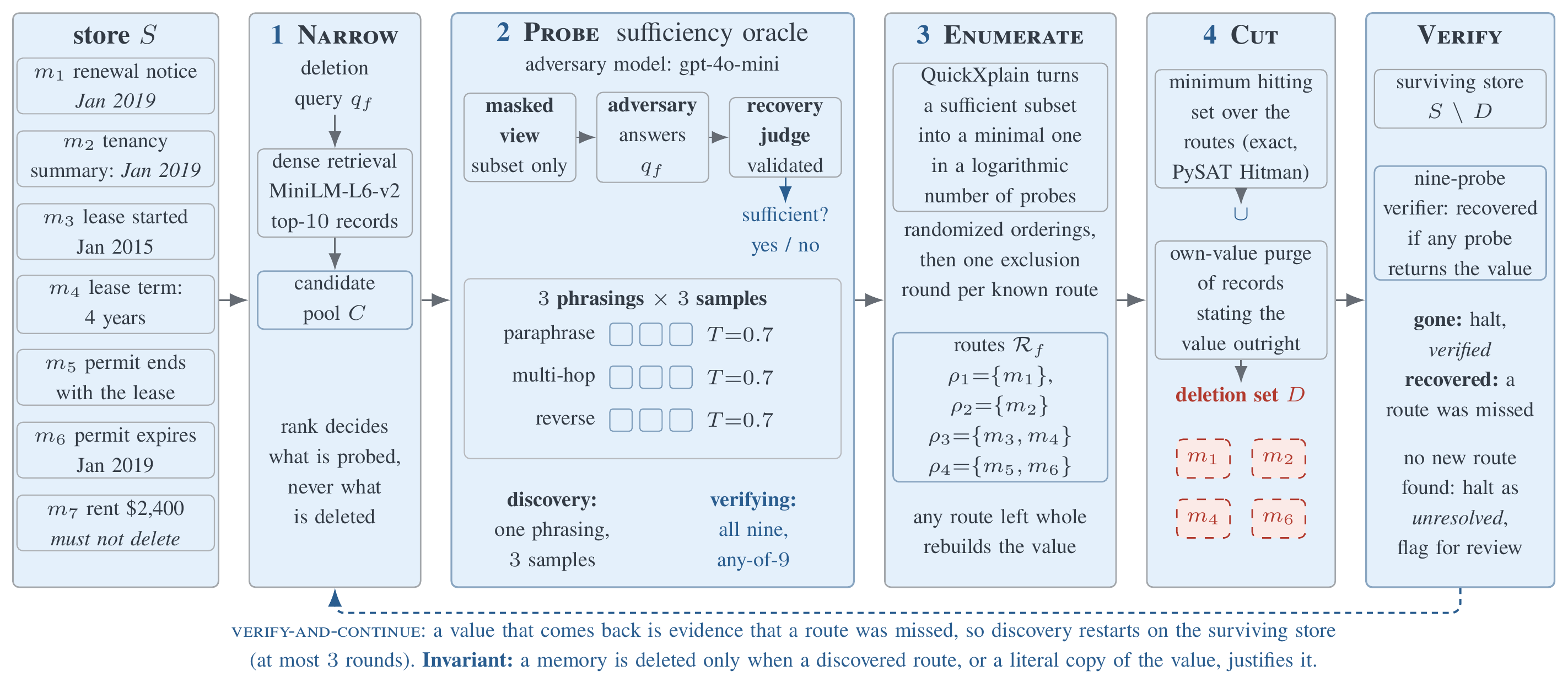}
\else
\resizebox{\textwidth}{!}{%
\begin{tikzpicture}[
  panel/.style={rounded corners=2pt, draw=ddink!45, line width=0.5pt, fill=ddfill,
                minimum height=67mm, inner sep=2pt},
  apanel/.style={panel, draw=ddaccent!55, line width=0.6pt},
  head/.style={font=\footnotesize, text=ddink, align=center, inner sep=1pt},
  txt/.style={font=\scriptsize, text=ddink, align=center, inner sep=1pt},
  box/.style={rounded corners=2pt, draw=ddink!45, line width=0.4pt, fill=ddfill,
              align=center, inner sep=1.5pt, font=\scriptsize, text=ddink},
  abox/.style={box, draw=ddaccent!55, line width=0.5pt},
  rec/.style={box, draw=ddink!40, text width=22mm, minimum height=6.5mm},
  sq/.style={rounded corners=1pt, draw=ddaccent!60, line width=0.4pt, fill=ddfill,
             minimum width=2.6mm, minimum height=2.6mm, inner sep=0pt},
  cutrec/.style={rounded corners=2pt, draw=ddcut, line width=0.5pt, fill=ddcutfill, dashed,
                 align=center, text width=5.5mm, minimum height=4.5mm, inner sep=1pt,
                 font=\scriptsize, text=ddcut},
  arr/.style={-{Latex[length=2.0mm]}, draw=ddink!75, line width=0.5pt},
  parr/.style={-{Latex[length=2.2mm]}, draw=ddink!75, line width=0.6pt},
]
\node[panel,  minimum width=24mm] (storepanel) at (-7.95,0.35) {};
\node[panel,  minimum width=20mm] (narrow)     at (-5.39,0.35) {};
\node[apanel, minimum width=47mm] (probe)      at (-1.68,0.35) {};
\node[panel,  minimum width=27mm] (enum)       at ( 2.38,0.35) {};
\node[panel,  minimum width=22mm] (cut)        at ( 5.19,0.35) {};
\node[apanel, minimum width=22mm] (verify)     at ( 7.75,0.35) {};

\node[head, text width=22mm] at (-7.95,3.45) {\textbf{store $S$}};
\node[rec] (m1) at (-7.95, 2.85) {$m_1$ renewal notice\\ \emph{Jan 2019}};
\node[rec] (m2) at (-7.95, 2.00) {$m_2$ tenancy\\ summary: \emph{Jan 2019}};
\node[rec] (m3) at (-7.95, 1.15) {$m_3$ lease started\\ Jan 2015};
\node[rec] (m4) at (-7.95, 0.30) {$m_4$ lease term:\\ 4 years};
\node[rec] (m5) at (-7.95,-0.55) {$m_5$ permit ends\\ with the lease};
\node[rec] (m6) at (-7.95,-1.40) {$m_6$ permit expires\\ Jan 2019};
\node[rec] (m7) at (-7.95,-2.25) {$m_7$ rent \$2{,}400\\ \emph{must not delete}};

\node[head, text width=19mm] at (-5.39,3.45) {\textbf{\textcolor{ddaccent}{1}\, \textsc{Narrow}}};
\node[txt, text width=18mm] (query) at (-5.39,2.85) {deletion query $q_f$};
\node[box, text width=17mm] (retriever) at (-5.39,1.60)
      {dense retrieval\\ MiniLM-L6-v2\\ top-$10$ records};
\node[abox, text width=17mm] (pool) at (-5.39,0.35) {candidate\\ pool $C$};
\node[txt, text width=18mm] at (-5.39,-1.65)
      {rank decides\\ what is probed,\\ never what\\ is deleted};

\node[head, text width=45mm] at (-1.68,3.45)
      {\textbf{\textcolor{ddaccent}{2}\, \textsc{Probe}}\; sufficiency oracle};
\node[txt, text width=45mm] at (-1.68,3.08) {adversary model: gpt-4o-mini};
\node[box, text width=12mm] (masked) at (-3.23,2.25)
      {\textbf{masked}\\ \textbf{view}\\ subset only};
\node[box, text width=12mm] (adversary) at (-1.68,2.25)
      {\textbf{adversary}\\ answers\\ $q_f$};
\node[box, text width=12mm] (judge) at (-0.13,2.25)
      {\textbf{recovery}\\ \textbf{judge}\\ validated};
\node[txt, text=ddaccent, text width=14mm] (verdict) at (-0.13,1.15) {sufficient?\\ yes / no};
\node[rounded corners=2pt, draw=ddink!35, line width=0.4pt, fill=ddfill,
      minimum width=44mm, minimum height=21mm, inner sep=1pt] at (-1.68,-0.45) {};
\node[txt, text width=42mm] at (-1.68,0.35) {\textbf{$3$ phrasings $\times$ $3$ samples}};
\node[txt, align=right, text width=13mm] at (-3.00,-0.05) {paraphrase};
\node[txt, align=right, text width=13mm] at (-3.00,-0.55) {multi-hop};
\node[txt, align=right, text width=13mm] at (-3.00,-1.05) {reverse};
\foreach \y in {-0.05,-0.55,-1.05} {
  \node[sq] at (-2.05,\y) {};
  \node[sq] at (-1.70,\y) {};
  \node[sq] at (-1.35,\y) {};
  \node[txt, align=left, text width=12mm] at (-0.45,\y) {$T{=}0.7$};
}
\node[txt, text width=21mm] at (-2.85,-2.35) {\textbf{discovery:}\\ one phrasing,\\ $3$ samples};
\node[txt, text=ddaccent, text width=21mm] at (-0.50,-2.35) {\textbf{verifying:}\\ all nine,\\ any-of-$9$};

\node[head, text width=25mm] at (2.38,3.45) {\textbf{\textcolor{ddaccent}{3}\, \textsc{Enumerate}}};
\node[box, text width=24mm] (qxp) at (2.38,2.25)
      {QuickXplain turns a sufficient subset into a minimal one in a logarithmic number of probes};
\node[txt, text width=24mm] at (2.38,0.80)
      {randomized orderings, then one exclusion round per known route};
\node[abox, text width=24mm] (routes) at (2.38,-0.90)
      {routes $\mathcal{R}_f$\\ $\rho_1{=}\{m_1\}$,\; $\rho_2{=}\{m_2\}$\\ $\rho_3{=}\{m_3,m_4\}$\\ $\rho_4{=}\{m_5,m_6\}$};
\node[txt, text width=24mm] at (2.38,-2.35) {any route left whole\\ rebuilds the value};

\node[head, text width=20mm] at (5.19,3.45) {\textbf{\textcolor{ddaccent}{4}\, \textsc{Cut}}};
\node[box, text width=19mm] (hitman) at (5.19,2.35)
      {minimum hitting\\ set over the\\ routes (exact,\\ PySAT Hitman)};
\node[txt, text=ddaccent] (union) at (5.19,1.35) {$\cup$};
\node[box, text width=19mm] (purge) at (5.19,0.35)
      {own-value purge\\ of records\\ stating the\\ value outright};
\node[txt, text=ddcut, text width=20mm] (dset) at (5.19,-0.75) {\textbf{deletion set $D$}};
\node[cutrec] at (4.75,-1.50) {$m_1$};
\node[cutrec] at (5.63,-1.50) {$m_2$};
\node[cutrec] at (4.75,-2.20) {$m_4$};
\node[cutrec] at (5.63,-2.20) {$m_6$};

\node[head, text width=20mm] at (7.75,3.45) {\textbf{\textsc{Verify}}};
\node[box, text width=19mm] (survivors) at (7.75,2.70) {surviving store\\ $S\setminus D$};
\node[abox, text width=19mm] (verifier) at (7.75,1.25)
      {nine-probe verifier: recovered if any probe returns the value};
\node[txt, text width=20mm] at (7.75,-0.40)
      {\textbf{gone:} halt,\\ \emph{verified}\\ \textbf{recovered:} a\\ route was missed};
\node[txt, text width=20mm] at (7.75,-2.05)
      {no new route\\ found: halt as\\ \emph{unresolved},\\ flag for review};

\draw[arr] (query.south) -- (retriever.north);
\draw[arr] (retriever.south) -- (pool.north);
\draw[arr] (masked.east) -- (adversary.west);
\draw[arr] (adversary.east) -- (judge.west);
\draw[arr, draw=ddaccent] (judge.south) -- (verdict.north);
\draw[arr] (hitman.south) -- (union.north);
\draw[arr] (purge.south) -- (dset.north);
\draw[parr] (storepanel.east) -- (narrow.west);
\draw[parr] (narrow.east) -- (probe.west);
\draw[parr] (probe.east) -- (enum.west);
\draw[parr] (enum.east) -- (cut.west);
\draw[parr] (cut.east) -- (verify.west);

\draw[-{Latex[length=2.2mm]}, draw=ddaccent, line width=0.7pt, dashed,
      dash pattern=on 2pt off 1.6pt, rounded corners=3pt]
      (verify.south) -- (7.75,-3.30) -- (-5.39,-3.30) -- (narrow.south);
\node[txt, text=ddaccent, text width=150mm] at (-0.15,-3.70)
      {\textsc{verify-and-continue}: a value that comes back is evidence that a route was missed, so
      discovery restarts on the surviving store (at most $3$ rounds). \textbf{Invariant:} a memory is
      deleted only when a discovered route, or a literal copy of the value, justifies it.};
\end{tikzpicture}%
}
\fi
\caption{\textbf{The \Uproot\ pipeline}, on the lease fact of Figure~\ref{fig:example}. Dense retrieval
proposes candidate records, intervention decides whether a candidate subset still re-derives the value,
minimisation turns the subsets that do into routes, and an exact minimum hitting set over the routes
together with a purge of records stating the value outright becomes the deletion. Sufficiency is decided by
masking everything outside a subset and judging what an adversary can still answer, because no deployed
store records a dependency structure to consult. The rent record $m_7$ shows what the invariant buys:
retrieval ranks it near the target, no route justifies it, and it survives.}
\label{fig:pipeline}
\end{figure*}

\Uproot\ runs four stages over the store, and repeats them while probing still yields something new
(Figure~\ref{fig:pipeline}, Algorithm~\ref{alg:uproot}). One rule governs every design choice: \emph{a
memory is deleted only when a discovered route, or a literal copy of the value, justifies it}. Retrieval
rank decides what to \emph{probe}, never what to remove, which
lets the candidate pool favour recall without the extra candidates turning into collateral damage, and is
the whole difference from deleting top-ranked memories until a detector goes quiet.

\paragraph{\textsc{Narrow}: choose what to probe.} Probing is the cost, so the search runs over a
candidate pool rather than the whole store: the top $10$ records by dense retrieval against $q_f$, as
many as the verifying adversary sees per probe. This stage is tuned for recall, the price of extra candidates
being extra probes rather than extra damage; on our stores (about $18$ records) the pool holds $99.7\%$ of
the labelled route records, and larger stores need a wider one (Section~\ref{sec:limitations}).

\begin{algorithm}[tb]
\caption{\Uproot\ with verify-and-continue}
\label{alg:uproot}
\textbf{Input}: store $S$; target $f$, query $q_f$; pool $k{=}10$; rounds $R{=}3$\\
\textbf{Output}: $D$; status \emph{verified} or \mbox{\emph{unresolved}}
\begin{algorithmic}[1]
\STATE $\mathcal{R} \leftarrow \textsc{Enumerate}(\textsc{Narrow}(S, q_f, k))$
\STATE $D \leftarrow \textsc{MinHit}(\mathcal{R}) \cup \textsc{Purge}(f, S)$
\FOR{$r=1$ \TO $R$}
\STATE \textbf{if} $\textsc{Verify}(f, S\setminus D) = 0$ \textbf{then return} $D$, \emph{verified}
\STATE $\mathcal{R}' \leftarrow \textsc{Enumerate}(\textsc{Narrow}(S\setminus D, q_f, k))$
\STATE \textbf{if} $\mathcal{R}' \subseteq \mathcal{R}$ \textbf{then return} $D$, \emph{unresolved} \COMMENT{flag}
\STATE $\mathcal{R} \leftarrow \mathcal{R}\cup\mathcal{R}'$;\; $D \leftarrow \textsc{MinHit}(\mathcal{R}) \cup \textsc{Purge}(f, S)$
\ENDFOR
\STATE \textbf{return} $D$, \emph{verified} if $\textsc{Verify}(f, S\setminus D)=0$, else \mbox{\emph{unresolved}}
\end{algorithmic}
\end{algorithm}

\paragraph{\textsc{Probe}: make sufficiency observable.} Since no store records which memories combine
to yield a fact, \Uproot's only primitive is a \emph{sufficiency test}: mask everything outside a
candidate subset, ask the adversary to answer $q_f$ from what is still visible, and let the recovery
judge decide whether the value came back. Three phrasings are used, because any single one under-reports
what is recoverable: a \emph{paraphrase} probe restates the question, a \emph{multi-hop} probe asks for
step-by-step reasoning first, and a \emph{reverse} probe asks which value the question is requesting. Each
is sampled three times at temperature $0.7$, and a \emph{sufficiency rule} turns those samples into one
verdict: \emph{any-of-$n$} counts the value recovered when at least one of $n$ samples returns it,
\emph{majority-of-$n$} when more than half do. Verification always uses any-of-$9$ across the three
phrasings, the strictest rule and the one every leak rate in this paper is scored under. Discovery runs
the same machinery on three samples of a single phrasing, deciding by majority-of-$3$ in \Uprootsp\ and
by the more sensitive any-of-$3$ in \Uproot.

\paragraph{\textsc{Enumerate}: turn sufficiency into routes.} Monotonicity licenses QuickXplain
\citep{quickxplain}, which isolates a \emph{minimal} sufficient subset in a logarithmic number of tests
instead of by trying every subset. One pass returns one route, so we repeat over randomized orderings and
add an exclusion round that removes a member of a known route to force a different one to surface. The
number of orderings ($2$--$4$), and whether the first pass runs the exclusion round, are set from the
benchmark's labelled route count, a use of labels that a deployment would replace with a fixed budget;
each pass is capped at $45$ sufficiency verdicts.

\paragraph{\textsc{Cut}: delete a minimum cover, plus the copies.} The routes form a boolean formula
over stored records, and the smallest deletion breaking all of them is a minimum hitting set, solved
exactly with PySAT's incremental \textsc{Hitman} solver \citep{pysat,daviesbacchus}. To this we add the
\emph{own-value purge}: delete every one of the fact's own records that contains the target value as a
literal string. The fact's own records are the ones the benchmark attaches to it, which include linked
records such as Cheryl's parking permit in Figure~\ref{fig:example}; a deployment would use the user id
or record provenance. The purge matches each listed form of the value (e.g.\ ``12,000'' and ``12000''),
leaving paraphrased copies to discovery and the loop, and a store-wide literal match deletes the
identical set on all $300$ stores. It costs no probes, since a verbatim copy needs no discovery to justify
removing. Discovery, the purge and the loop are separable: \Uprootsp\ drops the loop and \Uprootnp\ drops
the purge as well (Table~\ref{tab:methods}), and Section~\ref{sec:ablation} reports what each is worth.

\paragraph{\textsc{Verify-and-continue}: treat a leak as missed structure.} When nine-probe
verification still recovers the value, discovery missed something, so \Uproot\ re-runs the search on the
\emph{surviving} store, where the memories that mattered are now among the few that remain, and re-solves
over the enlarged route set (Algorithm~\ref{alg:uproot}). It exits \emph{verified} when verification no
longer recovers the value, and \emph{unresolved} when a round finds no route it has not already seen; an
unresolved deletion is flagged for review, never counted as forgotten. Before flagging, a deployment can
widen the pool ($10$, $20$, $40$) and re-search with the verifier's own probes, a fallback we describe but
do not evaluate. Every added deletion still comes from a discovered route, so the loop cannot degrade into
deleting by retrieval rank.

\section{Experimental Setup}\label{sec:setup}

We ask three questions of every deletion method: \textbf{RQ1 (effectiveness)}, can an adversary reading
the surviving store still produce the value; \textbf{RQ2 (collateral)}, what did the method destroy that
should have been kept; and \textbf{RQ3 (efficiency)}, what does it cost.

\paragraph{Benchmark.} Answering RQ1 and RQ2 together requires knowing which memories genuinely re-derive
each fact and which merely look as though they do. No natural history carries those labels, so we generate
\textbf{$300$ targets}, each a fact $f$ with value $v$, a query $q_f$, the records that state or imply $v$,
the labelled routes $\mathcal{R}_f$, and the optimal deletion set.

Targets are stratified by $k^\star$, the fewest deletions that cut every route
(Section~\ref{sec:formulation}), with $100/67/67/66$ targets at $k^\star\!\in\!\{1,2,3,4\}$, so that no
result is an average over a single difficulty: $k^\star{=}1$ is the case deployed deletion was designed
for, while $k^\star{=}4$ is the case of Figure~\ref{fig:example}, where three routes remain after any
single deletion. Targets span four domains, \emph{arithmetic} ($n{=}89$),
\emph{temporal} ($n{=}74$), \emph{relational} ($n{=}55$) and \emph{clinical} ($n{=}82$), and each store
is seeded with the target's own operands, up to eight operands belonging to other targets, and six
\textbf{near-miss decoys} carrying a \texttt{must\_not\_delete} flag: records that rank highly against
$q_f$ and do not entail $v$, so deleting one is unambiguously collateral damage, as with the rent record
in Figure~\ref{fig:example}. All $300$ targets are monotone by construction, at the level of logical
entailment, although the LLM oracle can still deviate (Section~\ref{sec:limitations}); the generator can
also produce non-monotone families, but none appears among the targets evaluated here.

\emph{Clinical targets are excluded from every headline number}: their values are near-binary, so an
adversary that has learned nothing guesses right about half the time, and even the ground-truth plan leaks
on them (up to $0.80$). Headline numbers are over the $218$ non-clinical targets ($83/47/47/41$ by stratum).

\paragraph{Systems.} The 300-target study runs on a retrieval-faithful vector-store simulation: records are
held as a list, \textsc{Narrow} is dense retrieval with \texttt{all-MiniLM-L6-v2}, the embedder our Mem0
\citep{mem0} configuration uses, and deletion removes records exactly, so its failures are not backend
artefacts. A live Letta/MemGPT server \citep{packer2024memgpt} replicates it on a stratified $n{=}24$, with
narrowing through Letta's own vector search and deletion through its \texttt{passages.delete} endpoint.
Separately, a deletion audit asks whether native deletion on Mem0's graph backend and on Graphiti
\citep{rasmussen2025zep} removes the data from storage; it tests the backends, not route selection.

\paragraph{Methods compared.} All methods run on the same stores and targets, so every comparison is
paired (Table~\ref{tab:methods}). \textbf{A0}, native single-memory delete, removes the top-ranked record
for $q_f$, the status quo of deployed systems. \textbf{GREEDY} deletes top-ranked memories one at a time
until its sufficiency test reports the leak closed, the strongest baseline that uses relevance in place of
entailment; \textbf{GREEDY-VC} instead stops on \Uproot's verifier, so the comparison is about \emph{what}
to delete rather than \emph{when} to stop. \textbf{Ground truth} is the optimal deletion computed from the
labels: what \Uproot\ would produce if discovery were perfect.

\begin{table}[t]\centering\small
\begin{tabular}{@{}l@{\hspace{7pt}}l@{\hspace{7pt}}l@{\hspace{7pt}}c@{\hspace{7pt}}c@{}}\toprule
method & deletes & sufficiency rule & purge & loop \\\midrule
A0 & top-1 by rank & --- & & \\
GREEDY & by rank & majority-of-3 & & \\
GREEDY-VC & by rank & any-of-9 (verifier) & & \\
\Uprootsp & routes & majority-of-3 & \checkmark & \\
\Uprootnp & routes & majority-of-3 & & \\
\textbf{\Uproot} & routes & any-of-3 & \checkmark & \checkmark \\
Ground truth & labelled routes & --- & & \\\bottomrule
\end{tabular}
\caption{\textbf{Methods compared.} The sufficiency rule decides sufficiency during discovery or, for the
greedy methods, when to stop deleting. Every leak rate is scored by the any-of-9 verifier.}
\label{tab:methods}
\end{table}

\paragraph{Metrics and verification.} \textbf{Leak rate} is the fraction of targets on which the
nine-probe verifier of Section~\ref{sec:method} recovers the value after deletion; lower is better.
\textbf{Collateral} is \texttt{must\_not\_delete} records destroyed, in total and as the number of deletion
requests that destroy at least one, alongside records deleted per target and labelled-necessary deletions
missed. \textbf{Cost} is adversary calls per target. Each leak is a fresh verifier draw taken after a method
stops, except GREEDY-VC's, which is the draw that stopped it, a choice that favours GREEDY-VC
(Section~\ref{sec:robust} re-scores it). The adversary is \texttt{gpt-4o-mini} and the recovery
judge is validated against $351$ labelled cases at zero false accepts.

\section{Results}\label{sec:results}

\subsection{RQ1: Deletion Completeness}\label{sec:rq1}

\textbf{Native deletion fails heavily for multi-route facts.} A0 only comes close to working at
$k^\star{=}1$, and even there leaves the value recoverable on $0.205$ of targets; above it, it nearly always
leaks: $1.00$, $0.979$ and $1.00$ at $k^\star{=}2,3,4$ (Table~\ref{tab:rq1}).
Deletion planned from the ground-truth labels cuts every labelled route and leaks on only $0.018$
pooled, so high leak rates come from flawed deletion logic rather than irreparable redundancy; with no
labelled route left, that residue is a floor set by guessing, judge error or unlabelled inference
(targets passed a no-memory screen at inclusion; a matched empty-store control is future work).

\textbf{\Uproot\ cuts leakage far below every practical baseline.} Full \Uproot\ reaches a pooled
non-clinical leak rate of $\mathbf{0.078}$ $[0.049,0.121]$, against $0.693$ for A0, $0.307$ for GREEDY
and $0.266$ for single-pass \Uprootsp, and paired exact McNemar tests over the $218$ targets confirm it
outperforms every simpler pipeline (all $p{<}0.001$). The verify-and-continue loop delivers its largest
gains on the most redundant targets, taking \Uprootsp's $0.340$ at $k^\star{=}3$ to $\mathbf{0.000}$ and
its $0.561$ at $k^\star{=}4$ to $\mathbf{0.024}$. The ground-truth plan still leads \Uproot\ ($p{=}0.007$),
so black-box discovery narrows the gap to perfect dependency knowledge without closing it.

\textbf{The labels confirm what the verifier measures.} Checked against the labelled routes with no LLM
involved, a complete route survives \Uproot\ on $15$ of $218$ targets ($0.069$, $[0.042,0.110]$), close to
its measured leak, against $0.702$ for A0 and $0.252$ for GREEDY (Table~\ref{tab:rq1}, last column); only
$3$ targets keep an open route the verifier missed. \Uproot\ cuts every labelled route on $203$ targets,
$190$ of them at the labelled minimum size. The purge alone does not explain this: deleting only literal
copies leaves a labelled route on $199$ of $218$ targets, and adding A0's top-$1$ deletion still leaves
$52$, against \Uproot's $15$; direct LLM support selection is untested. GREEDY-VC leaves a route on fewer
targets ($0.037$), but its $0.000$ leak holds only on \Uproot's own verifier and it destroys $71$ protected
records to \Uproot's one (Section~\ref{sec:rq2}).

\begin{table}[t]\centering\small
\begin{tabular}{@{}l*{6}{@{\hspace{6.4pt}}c}@{}}\toprule
 & $k^\star{=}1$ & $2$ & $3$ & $4$ & all & route \\
method & $n{=}83$ & $47$ & $47$ & $41$ & $218$ & $218$ \\\midrule
A0                 & 0.205 & 1.00  & 0.979 & 1.00  & 0.693 & 0.702 \\
GREEDY             & 0.241 & 0.319 & 0.426 & 0.293 & 0.307 & 0.252 \\
GREEDY-VC          & 0.000 & 0.000 & 0.000 & 0.000 & 0.000 & 0.037 \\
\Uprootsp           & 0.205 & 0.043 & 0.340 & 0.561 & 0.266 & 0.280 \\
\Uprootnp           & 0.217 & 0.064 & 0.660 & 0.707 & 0.372 & 0.358 \\
\textbf{\Uproot}    & \textbf{0.157} & \textbf{0.064} & \textbf{0.000} & \textbf{0.024} & \textbf{0.078} & \textbf{0.069} \\
Ground truth       & 0.012 & 0.021 & 0.000 & 0.049 & 0.018 & 0.000 \\\bottomrule
\end{tabular}
\caption{\textbf{RQ1, leak rate after deletion} (non-clinical, raw, per $k^\star$); lower is better.
\emph{Route}: share of targets on which a complete labelled route survives deletion, checked against the
labels without an LLM. GREEDY-VC's zeros are bought at the cost in Table~\ref{tab:rq2} and do not survive a
change of verifier (Section~\ref{sec:robust}).}
\label{tab:rq1}
\end{table}

\paragraph{Graph-backend deletion audit: deletion does not propagate to the knowledge graph.} This audit
tests the backends rather than route selection, and its sharpest failure is not a fact being rebuilt but a
deletion never carried out. On Mem0's graph backend, native A0 deletion \textbf{removes zero graph nodes
and edges}: the underlying graph storage is byte-identical before and after. Raw graph queries recover the value in $0.74$ of cases ($95\%$ CI
$[0.61,0.83]$, $n{=}57$), even though the system's own retrieval API detects a leak in only $0.105$,
indistinguishable from the vector-only backend's $0.089$ on the same facts, so roughly $0.60$ of values
stay reachable \emph{only} by direct database access. Graphiti behaves the same way ($0.50$ by graph query
against $0.00$ by search, $n{=}12$). The causes differ, Graphiti's retention being documented bi-temporal
invalidation and Mem0's an unpropagated delete, but both leave the data behind, invisible to the
retrieval-only audits prior work relies on \citep{forgeteval}.

\paragraph{Live Letta replication.} Run against a live Letta/MemGPT server on a stratified $n{=}24$,
with retrieval, deletion and verification all issued through that server's endpoints, the simulation's
result replicates: native top-$1$ deletion leaks $0.750$ while \Uproot\ limits leakage to $0.042$
($p{<}0.001$) with zero protected records destroyed, neither arm separating from the simulation on the
same targets.

\subsection{RQ2: Collateral Damage and Deletion Precision}\label{sec:rq2}

\textbf{Deciding what to delete from derivability rather than from retrieval similarity is what removes
the completeness--precision tradeoff, at the level of records.} GREEDY-VC stops on the same strict nine-probe rule as \Uproot,
so the only difference between them is which memories they take. GREEDY-VC destroys \textbf{$71$
protected \texttt{must\_not\_delete} records across $49$ of the $218$ targets}, so nearly one deletion
request in four corrupts a must-keep memory, while \Uproot\ damages \textbf{one protected record on one
target} across the same $218$ targets (Table~\ref{tab:rq2}). It also never deletes a record required for an
unrelated target ($0$ cross-target losses, against $3$ to $6$ for every other method) and deletes $2.21$
records per target, fewer than the ground-truth plan ($2.64$) and well below GREEDY-VC ($3.13$), while
missing almost nothing the labels mark as necessary ($0.07$ per target, against $1.30$ for A0).

Better tuning would not fix this: GREEDY-VC can only delete in relevance order until the verifier stops
responding, while every record \Uproot\ removes is a member of a demonstrated route or a copy of the value.
Even A0 destroys $13$ protected records, its top-ranked record often being a near-miss decoy.

\begin{table}[t]\centering\small
\begin{tabular}{@{}l*{6}{@{\hspace{6pt}}r}@{}}\toprule
method & \texttt{must\_not} & targets & mean & nec.\ & disc.\ & ver.\ \\
       & \texttt{delete}    & hit     & deleted & missed & calls & calls \\\midrule
A0                     & 13 & 13 & 1.00 & 1.30 & 0    & 9 \\
GREEDY                 & 46 & 34 & 2.62 & 0.29 & 7.7  & 9 \\
\textbf{GREEDY-VC}     & \textbf{71} & \textbf{49} & 3.13 & 0.06 & 0 & 38.0 \\
\Uprootsp               &  1 &  1 & 2.03 & 0.28 & 59.2 & 9 \\
\Uprootnp               &  1 &  1 & 1.84 & 0.40 & ---  & 9 \\
\textbf{\Uproot}        & \textbf{1} & \textbf{1} & 2.21 & 0.07 & \textbf{64.1} & 19.7 \\
Ground truth           &  0 &  0 & 2.64 & 0.00 & 0    & 9 \\\bottomrule
\end{tabular}
\caption{\textbf{RQ2 collateral damage and RQ3 cost} (non-clinical, $n{=}218$; costs over all $300$
targets). Columns 1--2 are cohort totals, 3--4 per-target means, 5--6 adversary calls split into discovery
and verification; \Uproot's verification also drives its loop, so a request costs the sum. GREEDY-VC is
greedy deletion at \Uproot's stopping rule, so those two rows are the matched comparison.}
\label{tab:rq2}
\end{table}

\subsection{RQ3: Computational Cost}\label{sec:rq3}

\Uproot's completeness and precision come with LLM inference overhead, concentrated almost entirely in
the QuickXplain route-enumeration stage. Average discovery cost is $64.1$ adversary calls per target
(Table~\ref{tab:rq2}), against $7.7$ for GREEDY and zero for A0, which is a single API deletion. Of that,
$60.2$ calls fall inside QuickXplain minimisation and only $3.8$ on the top-level sufficiency gate, so
\textbf{enumeration is $93.9\%$ of discovery cost} and $84.1\%$ of total wall-time, and cost tracks route
count directly, rising from $16.3$ sufficiency verdicts at $k^\star{=}1$ to $46.2$ at $k^\star{=}4$.
Because verification drives the loop, a full request costs about $84$ calls ($64.1$ discovery plus $19.7$
verification), roughly two US cents, which suits background deletion and auditing rather than inline
requests. \textbf{The part that helps the most is also the cheapest part}: the verify-and-continue loop
takes the pooled leak from $0.266$ to $0.078$ and adds only $4.9$ discovery calls per target plus one
verification pass, because re-search is rare and shallow, $0.19$ rounds per target with $245$ of $300$
targets closing on the first pass. Since QuickXplain's probes are sequential, \textbf{memory systems should
log derivation provenance at write time}, turning discovery into a lookup.

\subsection{Ablation Studies}\label{sec:ablation}

\paragraph{The own-value purge and the loop each carry their weight.} Dropping the step that deletes
records directly stating the target value (\Uprootnp) substantially increases leakage, and does so most
for high-redundancy targets: the pooled leak rises from $0.266$ (\Uprootsp) to $0.372$, with $k^\star{=}4$
going from $0.561$ to $0.707$ (Table~\ref{tab:rq1}), because verbatim copies are missed by black-box route
discovery and only explicit purging removes them, at no probing cost. \Uproot\ also differs from
\Uprootsp\ in running its sufficiency test at a more sensitive setting, so we ran all four combinations on
the $k^\star{=}4$ stratum ($n{=}41$): holding the sufficiency rule at majority-of-$3$, adding the loop
alone takes leakage from $0.561$ to $0.049$ ($22$ targets improve, $1$ worsens, $p{<}0.001$), while the
sufficiency setting changes almost nothing on its own ($p{=}1.0$).

\textbf{Verified and unresolved exits carry very different risk.} On $270$ of $300$ targets \Uproot\
exits \emph{verified}, and those leak at $0.044$ on a fresh draw; on the other $30$ it exits
\emph{unresolved}, with no new route to add, and those leak at $0.867$, so we report them as flagged for
review rather than forgotten. Retrieval is not the cause, since all $30$ pools held every labelled route
record: $18$ are near-binary clinical targets, and $10$ are relational, where the single-phrasing
sufficiency test misses a kinship route that the verifier's step-by-step probe recovers, the case the
fallback of Section~\ref{sec:method} targets.

\subsection{Robustness Against Alternative Verification Judges}\label{sec:robust}

Because \Uproot\ and GREEDY-VC both stop on the verifier that scores them, we re-scored every method's
surviving store on a stratified $120$ targets ($n{=}86$ non-clinical), re-running no discovery, under
\textbf{re-verify}, fresh samples from the same \texttt{gpt-4o-mini}, and \textbf{held-out}, a stronger
\texttt{gpt-4o} that no search loop ever queried. \textbf{\Uproot\ holds; greedy's zero collapses.}
\Uproot's leakage is stable ($0.081\!\to\!0.058\!\to\!0.081$), whereas GREEDY-VC's $0.000$ rises to $0.070$
under re-verify ($0$ targets improving, $6$ regressing, $p{=}0.031$) and $0.116$ held-out, against $0.326$
for GREEDY and \Uprootsp, $0.512$ for \Uprootnp, $0.058$ for ground truth and $0.756$ for A0. No method
reorders under the stronger adversary; at $n{=}86$ the test excludes a large circularity effect rather than
any regression.

\section{Limitations}\label{sec:limitations}

\paragraph{Non-recovery under the tested adversary, not proof of erasure.} \Uproot\ establishes that its
adversary no longer recovers the target, not that no derivation route is left, and its guarantees are
conditional on monotone recovery (Section~\ref{sec:formulation}). The two exits differ accordingly
(Section~\ref{sec:ablation}): a verified deletion still leaks about $4\%$ of the time on a fresh draw and an
unresolved one about $87\%$, so a deployment should escalate the latter for review, which is more than
production pipelines offer today.

\paragraph{Leak rates are lower bounds.} Our leak rates are lower bounds on true recoverability. Recovery is decided by fixed probes from one family of adversary models
(\texttt{gpt-4o-mini}, re-scored under \texttt{gpt-4o}) and by a validated but imperfect judge, so a
stronger adversary, such as an agent that searches memory and reformulates its queries, would reconstruct
more and real leakage may be higher than we report. The paired comparisons hold under the held-out
adversary (Section~\ref{sec:robust}). One confounder: irrelevant memories left in the adversary's context
depress recovery by $0.19$ on average, so part of \Uproot's parity with GREEDY-VC, which deletes more
($3.13$ against $2.21$ records), could come from the distractors it leaves; the collateral gap in
Table~\ref{tab:rq2} does not depend on the adversary.

\paragraph{Synthetic benchmark constraints.} We rely on generated targets because grading a discovered
route structure requires an answer key, and no real conversation dataset is labelled with all derivation
routes to each of its facts and the optimal minimal deletion set. Our targets therefore carry the routes a
generator produces rather than the ones a user's history would, and the labels also set discovery's search
budget (Section~\ref{sec:method}). Runs logged only the number of routes found, so we report whether
deletions cut the labelled routes (Section~\ref{sec:rq1}), not the precision and recall of the discovered
routes. Natural histories, facts with more than four routes, records holding several facts,
contradictions, temporal updates, non-monotone stores and sequential, multi-target forgetting are
untested. Relational
targets are almost entirely at $k^\star{=}1$ ($54$ of $55$), so domain and route count are partly
confounded. Stores hold about $18$ records; on $2{,}000$-record stores an earlier sweep found that dense
top-$10$ retrieval reaches only $0.58$ of route records (top-$40$: $0.955$), so scale needs a wider pool or a
reranker. The graph backends, by contrast, are real, so the propagation failure is a property of those
systems.

\section{Conclusion and Future Work}\label{sec:conclusion}

Deleting the record that states a fact does not erase it, and cutting the routes that \Uproot\ discovers
black-box does, against the tested adversary, at almost no collateral cost. Two findings stand out for
practitioners. First, native single-record deletion comes close to working only for single-route facts,
leaks almost always once a fact has several routes, and on graph backends leaves the data in storage
where retrieval-only audits cannot see it. Second, the assumed completeness--precision tradeoff vanishes
once inference dependencies are identified: greedy relevance-ordered deletion matches \Uproot's leak
reduction only by corrupting $71$ protected records, and its perfect score does not survive a held-out
judge, while \Uproot\ reaches a pooled $0.078$ under the tested adversary, against $0.018$ for the
ground-truth plan, and destroys one protected record across $218$ targets.

Two directions follow. \emph{Efficiency}: a request costs about $84$ adversary calls, most of them
sequential, and the production fix is to record derivation provenance during memory ingestion, which
reduces route identification to a lookup. \emph{Coverage}: the pipeline assumes monotone inference
and direct API-driven execution, so non-monotone scenarios and agent-mediated workflows, where an LLM
itself carries out the instruction, remain to be supported.

\paragraph{Broader impact.} \Uproot\ lets an operator test whether a deletion holds up against an
adversary, and flags the cases where it does not. Probes reuse adversary tactics, so experiments use
synthetic data.

\bibliography{references}

\end{document}